\documentclass{article}

\usepackage[preprint]{neurips_2026}

\usepackage[utf8]{inputenc} 
\usepackage[T1]{fontenc}    
\usepackage{hyperref}       
\usepackage{url}            
\usepackage{booktabs}       
\usepackage{amsfonts}       
\usepackage{nicefrac}       
\usepackage{microtype}      
\usepackage{xcolor}         

\usepackage{listings}%
\usepackage{algorithm}
\usepackage{algpseudocode}
\usepackage{longtable}
\usepackage{todonotes}  
\usepackage{xspace}
\usepackage{caption}
\usepackage{subcaption}
\usepackage{multirow}

\usepackage[acronym]{glossaries}
\makeglossaries  

\newacronym{TCV}{TCV}{Tokamak à Configuration Variable}
\newacronym{ELM}{ELM}{Edge Localized Mode}
\newacronym{MHD}{MHD}{Magnetohydrodynamics, or magneto fluid dynamics}
\newacronym{CFML}{CFM Loss}{Conditional Flow Matching loss}

\newglossaryentry{pd}{name={\ensuremath{\text{PD}_{H\alpha}}}, description={Photodiode signal measuring H\ensuremath{\alpha} (656\,nm) emission at the divertor, the primary ELM indicator through sharp transient peaks; also marks confinement mode via its baseline level. PD measurements depend on an unobserved, per-shot gain setting, so ELM peaks of the same underlying size can appear anywhere from small and attenuated to saturated and clipped depending on the shot}}
\newglossaryentry{dml}{name={\ensuremath{\text{DML}}}, description={Diamagnetic loop signal measuring the toroidal diamagnetic flux, correlated with total stored plasma energy; dips at each ELM crash and steps at mode transitions}}
\newglossaryentry{fir}{name={\,FIR: \ensuremath{n_{e,\text{core}}} }, description={Line-integrated core electron density from far-infrared interferometry, averaged along a central chord; rises at the L to H transition, falls at H to L, and shows brief drops during ELMs}}
\newglossaryentry{pohm}{name={\ensuremath{P_{\mathit{OHM}}}}, description={Ohmic heating power from particle friction in the plasma}}
\newglossaryentry{zaxis}{name={\ensuremath{Z_{\text{axis}}}}, description={Vertical position of the plasma magnetic axis, derived from the equilibrium reconstruction}}

\newacronym{FIR}{FIR}{Far-infrared laser interferometer}
\newacronym{PD}{PD}{Photodiode}
\newacronym{DML}{DML}{Diamagnetic Loop}

\newacronym{POHM}{POHM}{Plasma-generated Ohmic Power }
\newacronym{ZAXIS}{Z-Axis}{ Center of the core plasma on the vertical z-axis }

\newacronym{NBI}{NBI}{ Neutral-beam injection }
\newacronym{ECRH}{ECRH}{ Electron Cyclotron resonance heating }
\newacronym{PLASMAFLOW}{\textsc{PlasmaFlow}}{Probabilistic Learning Architecture for Simulating Mode-dependent, Aperiodic Fluctuations in Long Output Windows}

\newcommand{\diagFIR}{\glslink{fir}{\ensuremath{\mathit{FIR}}}}
\newcommand{\diagPD}{\glslink{pd}{\ensuremath{\mathrm{PD}_{H\alpha}}}}
\newcommand{\diagDML}{\glslink{dml}{\ensuremath{\mathit{DML}}}}
\newcommand{\diagPOHM}{\glslink{pohm}{\ensuremath{P_{\mathit{OHM}}}}}
\newcommand{\diagZaxis}{\glslink{zaxis}{\ensuremath{Z_{\text{axis}}}}}

\newglossaryentry{elm}{
name=Edge Localized Mode,
description={
Edge Localized Modes (\acrshort{ELM}s) are energetic bursts of particles from the confined plasma. They occur mostly in H-mode, when the edge pressure gradient and current density exceed a stability limit. As they develop, they tear through the steep pressure gradient (the confined plasma edge).  The moment of bursting after such a pressure buildup appears partly dictated by some stochastic variation. ELMs vary in size and frequency (Type I, II, III, and others) and are detected through e.g. photodiode diagnostics measuring emitted photons from the plasma at high sampling frequencies. We refer the curious reader to \citep{connor_edge_2008, kirk_elm_2004}.
}
}
\newglossaryentry{cmode}
{
    name=confinement mode,
    description={Plasma confinement modes describe operational regimes in tokamaks, with L-mode showing high turbulence and low energy retention, and H-mode exhibiting improved confinement due to an edge transport barrier.  The transition from L-mode to H-mode is critical for performance and is enabled by increased heating energy. H-mode is also associated with increased occurrence of \acrshort{ELM}s: short term, energetic bursts of particles that tear through the transport barrier. An intermediate mode between L and H is referred to as Dithering (D)}
}
\newglossaryentry{submode}
{
    name=submode,
    description={Not strictly defined, qualitative variations in diagnostic signal behavior that can further nuance the various dynamics possible within a formal confinement mode. For instance, within H mode, there is a significant difference between windows containing type-I ELMs vs other (smaller) types. Submode is the term we use to refer to changes in oscillation patterns, ELM frequency or amplitude, baseline drift, and other features that differentiate trajectories without implying a formal confinement mode change. These nuanced submode dynamics should be represented by a simulator, just as well as formal confinement modes}
}
\newglossaryentry{shot}
{
    name=shot,
    description={Also referred to as ``plasma discharge'', a shot is a single run of an experiment, such as those conducted in the TCV, a plasma confinement device}
}

\newglossaryentry{transient}{
name=transient event,
description={Signal processing term used for short-lived, high-amplitude pulses or sharp changes to a value in a system, which is then followed by a return to the steady system state. The temporally random peaks that characterize ELMs are the prime transients of interest for this research. Transient events are often related to tipping points in electrical and mechanical systems and lead to high Lipschitz constants in measured trajectories}
}

\newcommand{\xwh}{\mathbf{x}_{W_H}}

\newcommand{\xwf}{\mathbf{x}_{W_F}}

\newcommand{\cw}{\mathbf{c}_{W_H:W_F}}

\newcommand{\model}{\acrshort{PLASMAFLOW}\xspace}

\NewDocumentCommand{\itodo}{O{} m}{
  \todo[color=red!50, inline, caption={Todo}, #1]{#2}
}

\title{PLASMAFLOW: Data-driven simulation of tokamak plasma diagnostics}

\author{%
Milan Tresoor\\
\texttt{m.tresoor@student.tue.nl} \\
  \And
  Mohammadmahdi Mehmanchi\\
  \texttt{m.mehmanchi@tue.nl} \\
  \AND
  Simon Martinus Koop  \\
  \texttt{s.m.koop@tue.nl} \\
  \And
  Vlado Menkovski \\
  \texttt{v.menkovski@tue.nl} \\
  \And
  \\
  Department of Mathematics and Computer Science,\\
  Eindhoven University of Technology
}

\begin{document}

\maketitle

\begin{abstract}
Simulators of fusion reactors can support the search for plasma control strategies. They must be able to predict \acrlong{ELM}s (\acrshort{ELM}s): instability events that come with the planned operating regime, but can damage reactor components. Physics-based simulation of \acrshort{ELM}s is computationally demanding, so we develop a data-driven simulator of tokamak diagnostics, trained on experimental data from \acrshort{TCV}. \acrshort{ELM} timing cannot be reliably predicted from the available conditioning information, and a timing-oracle experiment shows that this, not model capacity, prevents deterministic predictors from producing \acrshort{ELM} peaks. We address this with \model, a Flow Matching model on a U-Net backbone that autoregressively samples five diagnostic channels, conditioned on a history window and three actuator covariates. We introduce timing-tolerant \acrshort{ELM} metrics and show that \model reproduces the \acrshort{ELM} peaks that deterministic baselines average away, and generates rollouts of full discharges of up to 2.4\,s without collapse.
These results are a baseline toward fast learned plasma simulators, and suggest that generative models suit other domains where transients occur at unpredictable times.\footnote{Code available at \url{https://github.com/Trezorro/fusion-plasma-simulation}}

\end{abstract}

\begin{figure}[ht]
    \centering
        \noindent\makebox[\textwidth][r]{%
    \includegraphics[width=1.03\linewidth]{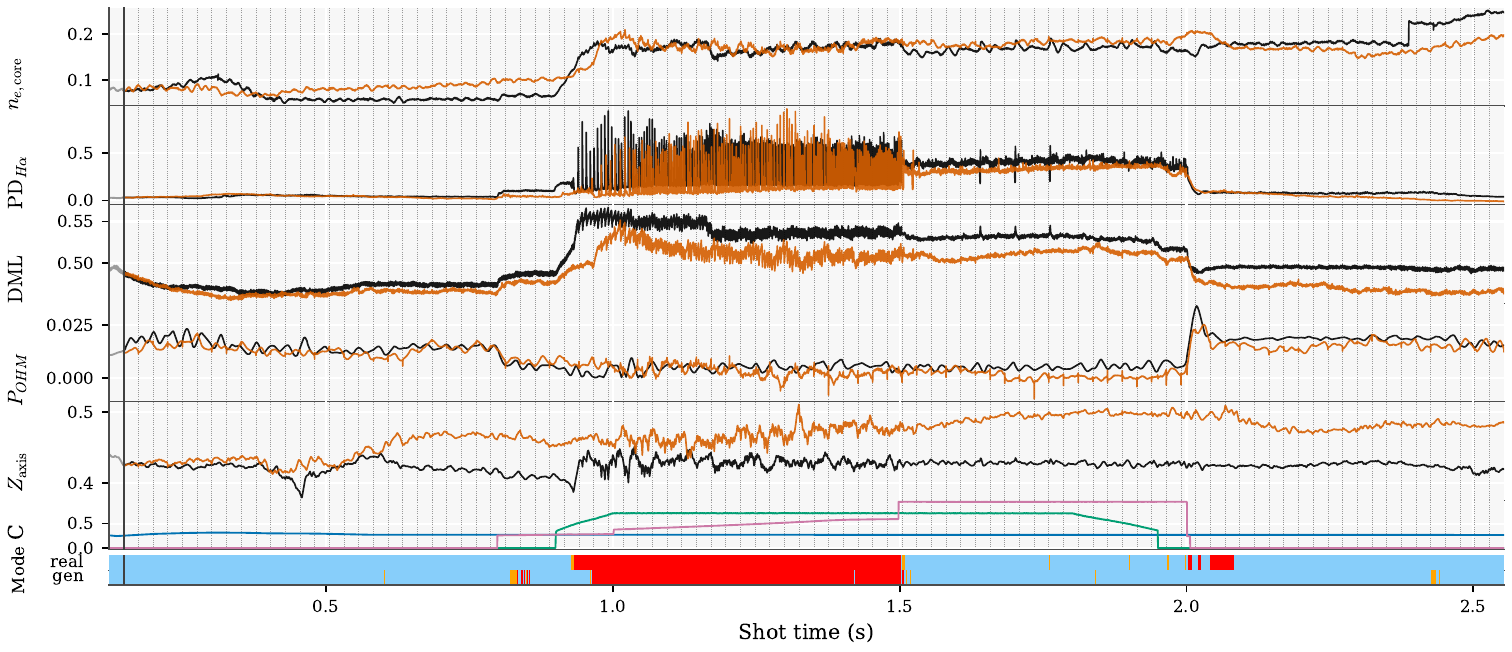}
  }
        \caption{\small The target diagnostics from shot 77409 recorded in \acrshort{TCV}. Previewing our results, the ground truth is shown in black, overlaid with a single sample from our \model model in orange, rolled out from 5\% of the shot. Top to bottom: the five target channels $\mathbf{x}$. Vertical lines mark the boundaries between the 94 autoregressive hops in this rollout. The first boundary is emphasized, denoting the horizon between the initial history window $W_H$ and the first forecast window $W_F$. The sixth row shows $\mathbf{c}$, containing three exogenous control covariates $P_{\textit{NBI}}$, $P_{\textit{ECRH}}$, and $I_{p,\textit{ref}}$. Finally, for demonstration, the confinement mode labels Low/Dithering/High denoted with blue, yellow, and red bars respectively, classified based on the recorded and generated \textit{PD} traces using the surrogate FNOLSTM classifier by \citet{poels_robust_2025}. }

    \label{fig:headline-qualitative}
\end{figure}
\section{Introduction}\label{sec:intro}

Progress in fusion research depends on exploring control strategies for tokamaks, and simulation allows this computationally, before committing scarce experimental time. Such a simulator must reproduce key operational events: the transitions between the confinement modes \textit{Low}, \textit{Dithering} and \textit{High}, and the \glspl{ELM} that accompany the \textit{High} mode planned for fusion reactors such as ITER \citep{shimada_progress_2007,labit_progress_2024}. \acrshort{ELM}s are edge instabilities, triggered when the edge pressure gradient and current density exceed a stability limit, and a large part of the energy each one expels reaches the divertor \citep{connor_edge_2008,loarte_characteristics_2003}. At reactor scale, these heat loads become an erosion concern \citep{loarte_characteristics_2003,shimada_progress_2007}.

Physics-based \acrshort{ELM} simulations exist \citep{hoelzl_jorek_2021,cathey_2020} but are computationally demanding, so we instead learn a simulator of the diagnostics from experimentally recorded data. Tokamak operation is monitored through a vast array of diagnostics, some fast and some slow. We model five fast ones that carry the \acrshort{ELM} and confinement-mode signatures.

\autoref{fig:headline-qualitative} shows one discharge, or ``shot'' from our test set collected in the \acrfull{TCV} \citep{poels_robust_2025}, overlaid with a sample from our \model model\footnote{PlasmaFlow: Probabilistic Learning Architecture for Simulating Mode-dependent, Aperiodic Fluctuations in Long Output Windows}. The confinement mode, classified based on the behavior of the Photodiode (PD) signal, is shown in the colored bars at the bottom of the figure.
During \textit{H} mode (red), diagnostic signals are particularly dominated by sharp transients, marking the occurrence of individual \acrshort{ELM}s. These peaky signatures span multiple diagnostic channels simultaneously, and are most clearly visible in the $\diagPD$ signal. 

The central difficulty for a data-driven simulator is that the timing of \acrshort{ELM}s and mode transitions varies between otherwise similar histories. The exact moment an \acrshort{ELM}'s stability limit is crossed depends on plasma edge conditions that the available diagnostics observe only indirectly \citep{rousseau_tokamark_2026}, so given a history window, the timing of the next transient event appears stochastic. Our timing-oracle experiment (\autoref{sec:experiments}) shows that a deterministic model trained on this data regresses to the mean because of this timing uncertainty, not for lack of capacity.

\paragraph{Modeling task.}
Thus, we instead treat the data-driven simulation of plasma diagnostics as a generative problem. Conditioned on an initial history window and the full actuator programming of a discharge, we aim to sample plausible trajectories of the target diagnostics in the following window. We later chain such samples into autoregressive rollouts.

Let $\xwh \in \mathbb{R}^{C_x \times L}$ be a history window of $C_x$ diagnostic channels sampled at 10\,kHz, and let $\cw \in \mathbb{R}^{C_c \times 2L}$ be the control covariates over the concatenated history and forecast span, where both windows have length $L = 256$ samples (25.6\,ms). The covariates are actuator quantities that are programmed before the discharge, so they are available over the forecast window as well as the history window. We model the future window as a draw from the conditional distribution
\begin{equation}
\xwf \sim p\big(\xwf \mid \xwh,\, \cw\big),
\label{eq:task}
\end{equation}
thus simulating how the diagnostics might have evolved under a given actuation program. We evaluate rollouts with timing-tolerant metrics that score \acrshort{ELM} frequency and size.

\section{Related Work}
\label{sec:related}

\paragraph{Data-driven fusion modeling.}
Data-driven models are increasingly being used as fast surrogates for tokamak dynamics. \citet{char2024fullshot} predict full DIII-D discharges with RNNs that emit a Gaussian over each 25\,ms step, and \citet{wang2025learning} learn a neural state-space model of \acrshort{TCV} rampdown dynamics. Neither resolves individual high-resolution transients, while \citet{samaddar2025elm} forecast the spatiotemporal evolution of individual \acrshort{ELM}s from DIII-D beam-emission spectroscopy signals. 
Recently, \citet{boschi_tokamind_2026} pretrained a multi-modal transformer on heterogeneous MAST diagnostics and evaluated it on the TokaMark benchmark \citep{rousseau_tokamark_2026}, whose window-to-window formulation with actuators is the deterministic counterpart of \autoref{eq:task}. Their model returns a single point estimate per window at horizons of at most 100\,ms. Notably, the $\mathrm{D}_\alpha$ channel that carries the \acrshort{ELM} signature is among the worst predicted outputs in that benchmark, and the authors report that rapidly varying signals remain a challenging setting. 

\paragraph{Probabilistic forecasting.} Pointwise regression is long known to collapse onto the conditional mean when the target is multimodal given the input \citep{bishop_mixture_1994}. Probabilistic forecasters instead sample from a learned conditional distribution, for example with diffusion \citep{rasul2021timegrad}. Flow Matching trains continuous normalizing flows by direct vector-field regression \citep{lipman2023flowmatching}. TSFlow \citep{kollovieh2025tsflow} applies Conditional Flow Matching with Gaussian-process priors to univariate forecasting, and FlowTS \citep{hu_flowts_2025} applies rectified flow to short windows of homogeneous multivariate benchmarks. \model instead targets heterogeneous, high-fidelity multichannel diagnostics conditioned on actuator signals, evaluated over long autoregressive rollouts.

\section{Method}
\label{sec:method}
     
\paragraph{Conditional Flow Matching.}
We train our model with Flow Matching \citep{lipman2023flowmatching} according to the stochastic interpolants framework \citep{albergo_stochastic_2023}. Our \model model learns a conditional velocity field $v_\theta$, parameterized by a modern U-Net \citep{ronneberger_u-net_2015}, that transports the prior $p_0$ to the data distribution $p_1$ along straight paths. Given samples $\xwf^{0} \sim p_0$, $\xwf^{1} \sim p_1$, and a flow time $\tau \sim \mathcal{U}[0,1]$, the interpolant and its target velocity are

\begin{equation}
\xwf^{\tau} = (1-\tau)\,\xwf^{0} + \tau\,\xwf^{1},
\qquad
v^{*} = \xwf^{1} - \xwf^{0},
\label{eq:interp}
\end{equation}
and the model is trained by regression onto that target, conditioned on $u = (\xwh, \cw)$:
\begin{equation}
\mathcal{L}(\theta) = \mathbb{E}_{\tau,\,\xwf^{0},\,\xwf^{1},\,u}
\Big[\big\lVert v_\theta(\xwf^{\tau}, \tau \mid u) - v^{*} \big\rVert^2\Big].
\label{eq:cfm}
\end{equation}
Only the target window is transported, while $u$ is held fixed along the entire path. Training is simulation free, and the pair $(\xwf^{1}, u)$ in \autoref{eq:cfm} is drawn from any valid start index in the training shots. We use an isotropic Gaussian prior with $\sigma = 0.5$ centered on the midpoint of the normalized $[0,1]$ signal space. 

\begin{figure}[t]
    \centering
    
    \noindent\makebox[\textwidth][c]{%
    \includegraphics[width=1.1\textwidth]{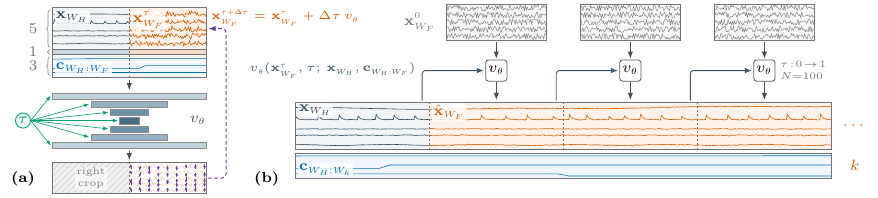}
  }
    \caption{\small\textbf{PlasmaFlow: Flow Matching loop and autoregressive rollout.} \textbf{(a)} One velocity prediction by the U-Net backbone, with the history window $\xwh$ (dark blue), the flow state $\xwf^{\tau}$ (orange), the three control covariates $\cw$ (blue rail) and the flow time $\tau$ (green). The dashed purple path is one Euler step, returning the updated state to the $\xwf^{\tau}$ slot. \textbf{(b)} Autoregressive rollout. Each $v_\theta$ box applies (a) repeatedly, integrating a fresh prior sample $\xwf^{0} \sim \mathcal{N}(0.5, \sigma^2)$ from $\tau = 0$ to $\tau = 1$, conditioned on the window immediately below it. The generated window becomes the history of the next hop, so at hop $k$ the model has consumed $k$ windows of its own output, while the covariates up to window $k$, $\mathbf{c}_{W_H:W_k}$, are read from the data at every hop.}
    \label{fig:architecture}
\end{figure}

\paragraph{Architecture.}
\autoref{fig:architecture}a shows how $v_\theta$ receives its conditioning. The history window $\xwh$ is concatenated along time with the current flow state $\xwf^{\tau}$, and stacked along the channel dimension with a binary indicator marking the history window and with the covariates $\cw$ over the full $2L = 512$ span. The resulting $(C_x + 1 + C_c) \times 2L$ input passes through a four-level convolutional U-Net (hyperparameters in \autoref{tab:hyperparams}), with a sinusoidal and MLP embedding of $\tau$ added inside every residual block. The history half of the output is cropped away, so both the regression loss and the integration act on $\xwf$ only.

The convolutional backbone is a natural choice for this setting, as it permits straightforward conditioning on $\tau$ and its inductive biases correspond to several properties of the signal. Translation equivariance means an \acrshort{ELM} shape learned at one position in the window is available at every other position, and similarly we can share parameters across the two windows of covariates $\cw$, whose distribution is identical. The encoder-decoder bottleneck is where a compressed estimate of the plasma state, conditioned on the history and covariates, is expected to be learned. The skip connections then supply the shape detail of individual predicted events. Generating a whole window per forward pass, sometimes called temporal bundling, reduces the number of forward passes required to reach a given horizon, which is what makes the rollouts of Section~\ref{sec:experiments} affordable \citep{brandstetter_message_2023}.

\paragraph{Single window inference.}
Starting from an independent prior draw, samples are drawn by integrating the learned field from $\tau = 0$ to $\tau = 1$ with forward Euler in $N = 120$ time steps using time warping \citep{karras2022elucidating}, following the dashed purple path in \autoref{fig:architecture}a,
\begin{equation}
\xwf^{\tau_{i+1}} = \xwf^{\tau_i} + (\tau_{i+1} - \tau_i)\, v_\theta(\xwf^{\tau_i}, \tau_i \mid u),
\qquad
\tau_i = 1 - (1 - i/N)^{\rho},
\label{eq:euler}
\end{equation}
where $\rho = 2$ concentrates steps near $\tau = 1$, at which the fine shapes resolve. The conditioning is identical at every step, so the prior draw is the only source of stochasticity. 
 
\paragraph{Autoregressive rollout.}
The single-window formulation above is used as a simulator by chaining it, as shown in \autoref{fig:architecture}b. Given a start index in a shot, the first window $\xwf$ is generated conditioned on the recorded history $\xwh$ at that index. Each generated window then becomes the history for the next generation, with a fresh prior draw and a full integration of \autoref{eq:euler} at every hop, while the covariates continue to be read from the recorded discharge at every step.   Windows do not overlap, so the advance per step is $L$, and a rollout continues until the discharge ends.%

\section{Experiments}
\label{sec:experiments}
\paragraph{Data.}
We use the public \acrshort{TCV} confinement-state dataset \citep{poels_robust_2025}, containing
multichannel diagnostic time-series from experimental tokamak discharges at 10\,kHz. The generated channels are $X = \{\diagFIR, \diagPD, \diagDML, \diagPOHM, \diagZaxis\}$. We use the same split as \citet{poels_robust_2025}, at the level of whole shots (203 train, 30 validation, 43 test).
All channels are min-max normalized to $[0,1]$ with statistics computed across all training shots.

\subsection{Timing-oracle experiment}
We first qualitatively examine the challenge of generating stochastic transient peaks. The sharp \acrshort{ELM} peaks in the PD signal occur at unpredictable times relative to the conditioning history, which makes them hard to learn under a pointwise loss. We compare three variants with identical backbone architecture: \model{} trained with Flow Matching, a deterministic U-Net trained with MSE regression, and the same deterministic model but conditioned on an ``oracle'' covariate which intentionally \textit{leaks} \acrshort{ELM} event timing. We train this oracle-conditioned U-Net by replacing the covariate $I_{p,\textit{ref}}$, the current reference planned before shot execution, with the measured current $I_p$, which shows a small characteristic response at each \acrshort{ELM}, handing the event timing to the U-Net through $c$ while leaving everything else unchanged.
\begin{figure}[hbt]
     \centering
     \includegraphics[width=1\linewidth]{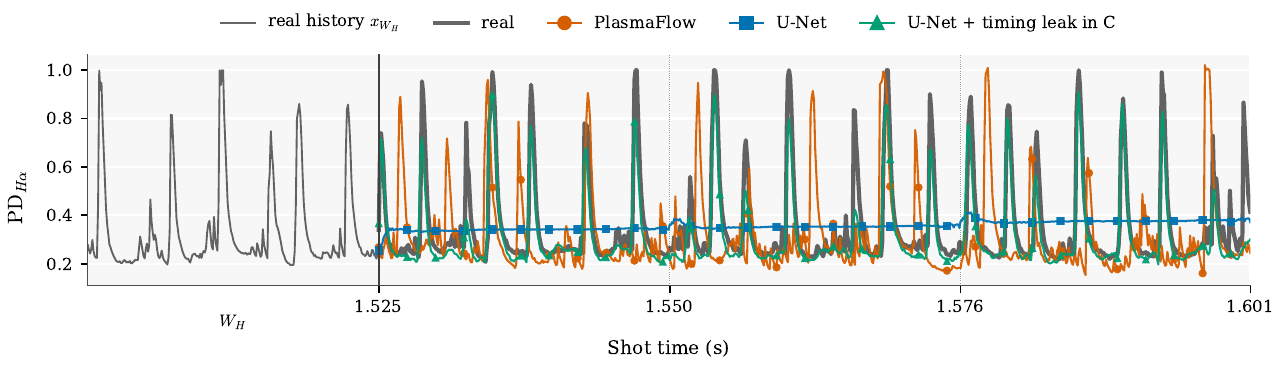}
     \caption{\small Rollout comparison across three autoregressive hops on shot 73631, started at $t=1.525$\,s (75\% of the shot), showing only the $\mathrm{PD}_{H\alpha}$ channel. Ground truth is shown in dark grey, the deterministic U-Net baseline in blue, the oracle-conditioned U-Net in green, and \model{} in orange. The oracle reads the measured plasma current, which leaks \acrshort{ELM} timing. It is not a valid simulator and only shows that the U-Net can represent the peaks.}
     \label{fig:timing-oracle-experiment}
\end{figure}

 In Figure~\ref{fig:timing-oracle-experiment} we see that the deterministic U-Net collapses to the signal mean and generates no \acrshort{ELM} structure. Given the timing oracle, the same network predicts \acrshort{ELM} peaks close in location and shape, so representational capacity is not the bottleneck. The oracle is not a valid simulator, since it is handed the timing that a simulator must generate itself, and serves only as a diagnostic upper bound. \model{}, trained with the same architecture and the leakage-free covariates, reproduces \acrshort{ELM} peaks of desired shape and amplitude without being given the timing, and yields samples with plausible timing variability.
 This leads us to believe that the deterministic formulation itself is the main hindrance for models to generate transient peaks under timing uncertainty. The missing ingredient is timing information, which the oracle supplies directly and a distributional objective such as Flow Matching replaces by sampling. We discuss this further in Appendix~\ref{app:deterministic-failure}.

\subsection{Rollout quality evaluation}
\paragraph{Metrics.}

Evaluating diagnostic rollouts is not straightforward, since shots vary widely and no established target defines what a simulator must reproduce. Existing benchmarks score pointwise errors \citep{rousseau_tokamark_2026}, but under stochastic \acrshort{ELM} timing these reward the mean collapse shown in \autoref{fig:timing-oracle-experiment}. We instead score the events introduced in \autoref{sec:intro}: confinement-mode transitions, and \acrshort{ELM}s through their frequency and size \citep{loarte_characteristics_2003}. We extract peaks and their prominence $\pi$ \citep{2020SciPy-NMeth} on \acrshort{PD} and \acrshort{DML}, the channels with the clearest \acrshort{ELM} signature. The absolute peak-count error, $|\Delta N|$, penalizes both missed \acrshort{ELM}s and spurious peaks per half, and so reflects \acrshort{ELM} frequency. The peak error $E_{OT}$, an unbalanced optimal transport cost \citep{chapel_partial_2020}, matches simulated to ground truth peaks and charges both timing offsets and prominence mismatch, a proxy for \acrshort{ELM} size (Appendix~\ref{app:ot_metric}). The micro-averaged Dice score $\mathcal{D}$\footnote{For these single-label sequences, the micro-averaged Dice score equals per-timestep accuracy.} between L/D/H label sequences from the surrogate classifier of \citet{poels_robust_2025} measures whether the simulation enters and leaves \textit{High} mode when the discharge does.

\paragraph{Baselines.} In addition to evaluating our model with and without Flow Matching (\model vs U-Net), we compare against three deterministic forecasters from the literature. \textsc{DLinear} is a simple linear reference \citep{zeng2023transformers}, \textsc{iTransformer} applies attention over variate tokens \citep{liu2024itransformer}, and \textsc{TiDE} is an MLP encoder-decoder that incorporates dynamic covariates \citep{das2023tide}. All baselines are trained in the same way as U-Net and implemented via TSLib \citep{wang2024tssurvey}. We draw 30 samples per start point from \model and one from each deterministic model.

 Rollouts start halfway through each test shot, and by splitting the first twelve generated windows into two equal halves, we can see whether simulation quality remains stable with rollout depth.

\begin{table}[ht]
\centering
\caption{\small Autoregressive rollout quality by rollout depth. Rollouts start at 50\% of each shot, skipping the largely \acrshort{ELM}-free start-up phase, and run for 12 consecutive windows (307\,ms). The early half scores the first six generated windows, the late half the last six. $E_{\mathrm{OT}}$: peak transport error, $|\Delta N|$: peak-count error, $\mathcal{D}$: mode-label Dice score. Values are means over the 43 test shots, where each \model metric is first averaged over its 30 samples. \textit{Constant L} always outputs \textit{Low} mode, the most common mode in the training set. Best results in bold, second best underlined.}

\label{tab:rollout_results_depth}
\small
\setlength{\tabcolsep}{3pt}
\begin{tabular}{lcccc@{\hspace{4pt}}c@{\hspace{10pt}}cccc@{\hspace{4pt}}c}
\toprule
& \multicolumn{5}{c}{\itshape Early half, windows $0$--$5$} & \multicolumn{5}{c}{\itshape Late half, windows $6$--$11$} \\
\cmidrule(lr){2-6}\cmidrule(lr){7-11}
& \multicolumn{2}{c}{\diagPD} & \multicolumn{2}{c}{\diagDML} & Modes & \multicolumn{2}{c}{\diagPD} & \multicolumn{2}{c}{\diagDML} & Modes \\
\cmidrule(lr){2-3}\cmidrule(lr){4-5}\cmidrule(lr){6-6}\cmidrule(lr){7-8}\cmidrule(lr){9-10}\cmidrule(lr){11-11}
Model & $E_{\mathrm{OT}}\downarrow$ & $|\Delta N|\downarrow$ & $E_{\mathrm{OT}}\downarrow$ & $|\Delta N|\downarrow$ & $\mathcal{D}\uparrow$ & $E_{\mathrm{OT}}\downarrow$ & $|\Delta N|\downarrow$ & $E_{\mathrm{OT}}\downarrow$ & $|\Delta N|\downarrow$ & $\mathcal{D}\uparrow$ \\
\midrule
PlasmaFlow & $\mathbf{66.69}$ & $\mathbf{63.59}$ & $\mathbf{2.30}$ & $\mathbf{21.04}$ & $\mathbf{0.799}$ & $\mathbf{108.94}$ & $\mathbf{83.25}$ & $\mathbf{2.44}$ & $\mathbf{27.44}$ & $\mathbf{0.735}$ \\
U-Net & $149.33$ & $165.00$ & $8.25$ & $196.44$ & $0.750$ & $205.47$ & $166.88$ & $9.63$ & $204.21$ & $\underline{0.643}$ \\
TiDE & $\underline{121.18}$ & $125.02$ & $10.72$ & $166.28$ & $0.537$ & $\underline{190.19}$ & $118.56$ & $10.67$ & $164.42$ & $0.380$ \\
iTransformer & $141.01$ & $\underline{96.79}$ & $13.08$ & $245.49$ & $0.671$ & $207.68$ & $\underline{103.53}$ & $15.48$ & $257.98$ & $0.507$ \\
DLinear & $162.96$ & $302.65$ & $\underline{4.68}$ & $\underline{106.28}$ & $\underline{0.778}$ & $221.59$ & $301.00$ & $\underline{4.85}$ & $\underline{120.56}$ & $0.533$ \\
\addlinespace[2pt]
\textit{Constant L} & -- & -- & -- & -- & $0.476$ & -- & -- & -- & -- & $0.362$ \\
\bottomrule
\end{tabular}
\end{table}

\paragraph{Results.}  
    \autoref{tab:rollout_results_depth} shows that \model reproduces the \acrshort{ELM} peaks better than any baseline in both halves, with a lower $E_{\mathrm{OT}}$ than each baseline on at least 33 of the 43 test shots in every $E_{\mathrm{OT}}$ column. 
    Peak error increases with depth, with $E_{\mathrm{OT}}$ on \acrshort{PD} rising from $66.7$ to $108.9$.
    Since the late half has more \acrshort{ELM}s and therefore more transportable mass, the increased peak error is not fully attributable to compounding error.\footnote{The peak errors are read against roughly $350$ ground truth \acrshort{PD} peaks per half, of which $45.1_{\pm59.5}$ (mean and standard deviation across ground truth shots) are \acrshort{ELM}-scale ($\pi \geq 0.1$) in the early half, growing to $64.6_{\pm62.9}$ in the late half. For \acrshort{DML} we detect $171.3_{\pm34.5}$ and $167.3_{\pm37.9}$ peaks in the early and late half respectively.}
    
    In mode agreement, which requires anticipating transitions, all models exceed the \textit{Constant L} reference and \model has the highest mean score. 
    For \model, the fraction of timesteps predicted in each mode, averaged over shots, is within 7 percentage points of the ground truth and mode agreement drops less than for any baseline ($\mathcal{D}$ from $0.799$ to $ 0.735$), even though the late half has more H mode.
    In the late half, the deterministic U-Net scored 0.87 on shots that are more than half in H mode, but 0.39 on those more than half in L. Just as U-Net leans towards H mode, iTransformer and TiDE lean towards L mode and they scored better than \model mainly on shots dominated by that mode.

    Notably, \model in its late half still scores better on all peak metrics than every baseline does in its early half. Qualitatively, \autoref{fig:headline-qualitative} shows how \model generates \acrshort{ELM}s consistent across channels and over long rollouts, and Appendix~\ref{app:additional-results} shows further rollouts for our model and baselines.

\section{Discussion}

Given that transient \acrshort{ELM} peak timing cannot be reliably predicted from the available conditioning, a plasma confinement simulator must sample output generatively to obtain realistic trajectories. Deterministic baselines trained with pointwise loss average the \acrshort{ELM} peaks away (\autoref{fig:timing-oracle-experiment}), and our peak metrics reflect this. With the same U-Net backbone, using Flow Matching over a pointwise loss roughly halves the \acrshort{PD} peak error and cuts the peak-count error 2 to 2.6-fold on \acrshort{PD} and 7 to 9-fold on \acrshort{DML} (\autoref{tab:rollout_results_depth}). The rollouts in Appendix~\ref{app:rollout_model_comparisons} show agreement with our metrics. Our \model model samples \acrshort{ELM}s with timing and shapes visually consistent with the recorded discharges, while the baselines largely miss them. A comparison with diffusion may show whether this gain comes from Flow Matching itself or from distributional training in general. 

\paragraph{Limitations.} Shot length variation limited the rollout depth we could evaluate. Each sample is scored against a single recorded discharge, so part of its error reflects timing variability rather than model error. A timing-variation reference from recorded discharges with similar actuation, and a per-\acrshort{ELM} normalization of $E_{OT}$, which grows with the number of \acrshort{ELM}s, may make results more comparable.  Future work should focus on physics-grounded validation metrics and evaluations under counterfactual actuator programs. This, together with faster inference (\autoref{tab:compute}), would bring \model closer to use in real-world control studies.

\paragraph{Conclusion.} In summary, \model is, to our knowledge, the first model to generate full-length multichannel discharge diagnostics at the 10\,kHz dataset resolution, conditioned on actuator covariates. Qualitatively, over 94 hops, roughly 2.4\,s of plasma time, \model shows no collapse onto a degenerate output (\autoref{fig:headline-qualitative}), even though it is trained only on single-window prediction. Together with metrics that score transients by their statistics instead of the pointwise errors used in current benchmarks \citep{rousseau_tokamark_2026}, this sets a first baseline toward fast learned plasma simulators that reproduce the \acrshort{ELM} frequency and size that reactor control must manage.

{

\bibliographystyle{plainnat}
\bibliography{sn-bibliography}%
}

\newpage
\appendix
\printglossaries

\section{Implementation details and reproducibility}
\label{app:implementation}
All models are trained for max 120 epochs with Adam at a learning rate of
$5 \times 10^{-5}$, batch size 128 and gradient clipping at 10, with early stopping on
the validation loss. 
 Sampling uses 120 Euler steps with a warped step schedule
that places steps more densely near $\tau = 1$. All code, configurations,
documentation and the full set of experiment runs are publicly available.

\subsection{Computational cost}
\label{app:compute}

\begin{table}[b]
\centering
\caption{Compute cost of the headline \model model (\texttt{CNb}) on one A100
\texttt{3g.20gb} MIG slice. Inference figures use 120 Euler steps.}
\label{tab:compute}
\small
\begin{tabular}{llr}
\toprule
& Quantity & Value \\
\midrule
\multirow{3}{*}{Model}
& Trainable parameters & 69.1\,M \\
& Parameters in memory & 276\,MB \\
& Checkpoint on disk (weights + optimizer) & 791\,MB \\
\midrule
\multirow{5}{*}{Training}
& Epochs to early stop (best epoch) & 63 (42) \\
& Wall time, to best / total & 4.5\,h / 6.6\,h \\
& Per epoch & 375\,s \\
& Per optimizer step (1{,}500 per epoch) & 0.24\,s \\
& Peak reserved GPU memory & 19.7\,GiB \\
\midrule
\multirow{5}{*}{Inference}
& Per Euler step per window & 0.50\,ms \\
& Per generated window (batch 512) & 60\,ms \\
& Per test window, end to end with metrics & 96\,ms \\
& Test set, 61{,}459 windows & 1.6\,h \\
& Rollouts, 6{,}450 chains / 245{,}790 windows & 4.8\,h \\
\bottomrule
\end{tabular}
\end{table}

All timings below are for the headline \model model (\texttt{CNb}: no-leak covariates, Gaussian prior with $\sigma=0.5$, bottleneck attention disabled) and were measured on a single NVIDIA A100-SXM4-40GB card partitioned as a \texttt{3g.20gb} MIG slice on the Snellius cluster, with PyTorch 2.1.2 and CUDA 12.1 in full \texttt{float32}. Training ran for 63 epochs before early stopping (patience 20), with the selected checkpoint taken at epoch 42, reached after 4.5 hours. The complete run, including the periodic validation generation and plotting, took 6.6 hours. Each epoch draws 150 batches of 128 windows and expands them into 192{,}000 velocity-regression pairs by resampling the prior and the flow time ten times per batch (\autoref{app:batch-rematch}), giving 1{,}500 optimizer steps per epoch at roughly 0.24\,s per step. Peak reserved device memory was 19.7 of the 20\,GiB available on the slice, so the memory of the MIG partition, rather than throughput, sets the batch size.

Generation cost is linear in the number of Euler steps used to integrate the velocity field, which
is 120 for every reported result. Generating one 256-sample window costs 60\,ms at batch size 512, about $2.3\times$ the 25.6\,ms of plasma time it spans at 10\,kHz.

The end-to-end evaluation time of 96\,ms per window over the full test set is dominated not by the model but by the surrogate mode classifier and the peak, moment and mode metrics that run on every generated window. The autoregressive rollout evaluation is the most expensive artifact of the paper: 6{,}450
rollouts (43 test shots $\times$ 5 start fractions $\times$ 30 stochastic samples) chain 245{,}790
generated windows in 4.8 hours. \autoref{tab:rollout_results_depth} scores only the rollouts started at 50\% of the shot.

\paragraph{Batch rematching.}\label{app:batch-rematch}
\model training uses a procedure dubbed ``batch rematching'', in which each batch is paired against
several independent prior draws, each followed by its own gradient step, which increases GPU utilization by reducing I/O per interpolation, and reduces the variance of
the velocity target at no extra data cost. We observed that this also reduces the need for optimal transport, which itself presented marginal improvements in our setting and was thus disabled. The training loop is given as pseudocode in Algorithm \ref{alg:training}.

\begin{algorithm}[h]
\caption{Training step with batch rematching}
\label{alg:training}
\begin{algorithmic}[1]
\Require batch $(x^1, \xwh, \cw)$, rematch factor $R$, model $v_\theta$
\For{$r = 1, \dots, R$}
  \State zero gradients
  \State $x^0 \sim p_0$ \Comment{independent prior draw, same batch}
  \State $\tau \sim \mathcal{U}[0,1]$ \Comment{one $\tau$ per batch element}
  \State $x^\tau \gets (1-\tau) x^0 + \tau x^1$
  \State $\mathcal{L}_r \gets \lVert v_\theta(x^\tau, \tau \mid \xwh, \cw) - (x^1 - x^0)\rVert^2$
  \State backpropagate $\mathcal{L}_r$, clip gradients, take optimizer step
\EndFor
\end{algorithmic}
\end{algorithm}

\paragraph{Baseline integration.}
The deterministic baselines are trained inside the same module as the flow model, with
a single forward pass at fixed $\tau = 1$ regressed onto the future window under mean
squared error. They therefore share the data module, the normalization, the evaluation
code and the caching path with \model. The published models are vendored from TSLib \citep{wu2023timesnet, wang2024tssurvey} and used without modification apart from the changes required to accept the covariate tensor over the full window and to disable instance normalization, which would otherwise be computed over a window whose forecast half is zero-padded at input time.

\begin{table}[ht]
\centering
\caption{Architecture and optimization settings. Values are shared by \model and deterministic
U-Net except where noted.}
\label{tab:hyperparams}
\begin{tabular}{ll}
\toprule
Setting & Value \\
\midrule
Window length $L$ (history and forecast) & 256 samples (25.6\,ms) \\
Generated channels $C_x$ & 5 \\
Covariate channels $C_c$ & 3 \\
Conditioning & sequential concatenation over $2L$ \\
Base channel width & 64 \\
Channel multipliers & $[2,2,2,2]$ \\
Residual blocks per resolution & 2 \\
Normalization groups & 4 \\
Bottleneck self-attention & disabled \\
Per-level attention & disabled \\
Prior & Gaussian, $\sigma = 0.5$ \\
Batch rematch factor & 10 \\
Optimizer & Adam, lr $5\times10^{-5}$, no weight decay \\
Batch size & 128 \\
Epochs & 120, early stopping patience 20 \\
Gradient clipping & 10 \\
Integrator & forward Euler, 120 steps, warped schedule \\
\bottomrule
\end{tabular}
\end{table}

 \section{Further evaluation}

\paragraph{Interpretation of deterministic baseline failure modes.}\label{app:deterministic-failure}
Regression under a pointwise loss is known to collapse onto the conditional mean whenever the target is multimodal given the input, a phenomenon documented by \citet{bishop_mixture_1994}. \autoref{fig:timing-oracle-experiment} demonstrates that deterministic models suffer from this behavior when generating transient peaks with uncertain timing, and predictions collapse to the conditional mean of the signal. 

This difficulty is not specific to our setup: on the TokaMark benchmark \citep{rousseau_tokamark_2026}, a pretrained transformer forecasting the $\mathrm{D}_\alpha$ trace at 50\,kHz attains roughly twice the normalized error of the soft X-ray channels predicted from the same window \citep{boschi_tokamind_2026}, and on Mirnov coil signals, no benchmark model does better than a mean-prediction baseline. Those authors attribute the difficulty to representation and propose frequency-aware objectives. Our oracle experiment, in contrast, points to the objective itself:
with timing information available, our U-Net architecture recovers and generates plausible \acrshort{ELM} shapes, indicating that it is not limited by shape learning capacity, but rather that the deterministic formulation is what hinders it.

 Inspired by \citet{wang_diffusion_2024}, we postulate that Flow Matching avoids this problem because its objective supervises the model at intermediate points along a transport path rather than requiring a full committed estimate at training time, letting it represent a distribution over plausible timings instead of their average. This advantage may extend to related model formulations, such as diffusion models, which share similar iterative stochastic supervision under the framework of stochastic interpolants \citep{albergo_stochastic_2023}. Determining whether \model's advantage extends to diffusion and other generative architectures is future work.
 
\subsection{Peak evaluation with unbalanced optimal transport}
\label{app:ot_metric}
Evaluating sample quality is difficult in this domain. To our knowledge, no prior work proposes metrics for generative sample quality of plasma confinement diagnostics. Two requirements guide our design. First, a plausible mismatch in \acrshort{ELM} timing between a generated sample and the ground truth should not be punished harshly, since the stochastic timing of \acrshort{ELM}s is exactly what a model of this kind is meant to sample rather than reproduce exactly. Second, larger peaks should carry more weight than small ones, since large-prominence excursions in the PD signal are the ones associated with genuine \acrshort{ELM} activity, while small peaks are predominantly noise. A simpler alternative, a Wasserstein-1 distance between the normalized prominence distributions of generated and recorded peaks, satisfies neither requirement and has a third failure mode besides: it is blind to peak position, so it cannot express timing tolerance at all, it is blind to total peak mass, so a large missed \acrshort{ELM} and a missed noise blip cost the same, and it is undefined when either set is empty. 

We instead compare the recorded and generated peak sets as distributions over time, with peak prominence taken as the mass each peak contributes, and solve for the optimal transport of that mass between the two sets: transporting mass across time lets a model be tolerant of small timing shifts at a cost proportional to the shift, and weighting each peak by its own prominence lets missing a large \acrshort{ELM} cost more than missing noise, addressing both requirements directly rather than through a post-hoc weighting scheme.

\paragraph{Construction.} Peaks are detected with \texttt{find\_peaks} \citep{2020SciPy-NMeth} at prominence $\pi \geq 0.001$ on the $[0,1]$-normalized signal, once over the full trace with the recorded history prepended as left context, so that a peak near a window edge is measured against its true surrounding signal rather than a truncated one. The simulation starts at the 50\% mark of the shot, since \gls{elm} activity before this point is rare. The rollouts are split into two equal halves, or \textit{pools}, of six autoregressive windows each to test whether quality degrades with rollout depth. The two pools together evaluate 12 windows, which is the maximum allowed by the shortest shot in the test set. Peaks from all windows in a pool are combined per shot, and each peak enters as a point mass equal to its prominence at its time within the pool. The generated and recorded pools share a common time origin.

\paragraph{Objective.} For a pool with generated peaks $\{(t^g_i,p^g_i)\}_{i=1}^n$ and recorded peaks $\{(t^r_j,p^r_j)\}_{j=1}^m$, with $a=(p^g_i)_i$, $b=(p^r_j)_j$, we solve
\begin{equation}
E_{\mathrm{OT}} = \min_{\gamma\geq0} \sum_{ij}\gamma_{ij}\,|t^g_i - t^r_j| \;+\; \lambda\left(\lVert a-\gamma\mathbf{1}\rVert_1 + \lVert b-\gamma^\top\mathbf{1}\rVert_1\right),
\end{equation}
with units of prominence $\times$ ms. This decomposes as $E_{\mathrm{OT}} = E_{\mathrm{loc}} + \lambda(m_{\mathrm{miss}}+m_{\mathrm{false}})$, separating displacement cost from missed and spurious mass, and remains defined when either pool is empty: an empty generated pool gives $E_{\mathrm{OT}}=\lambda\lVert b\rVert_1$, the cost of predicting nothing.

\paragraph{Choice of $\lambda$.} Because matching a pair costs $|\Delta t|$ while dropping both sides costs $\lambda+\lambda$, a pair is matched only within a $2\lambda$ horizon, not $\lambda$. We set $\lambda=10\,$ms, roughly the median interval between large \gls{elm} peaks that we observed in H-mode sections. Failing to explain a peak then costs about as much as moving it by one typical inter-\gls{elm} interval, and a generated peak more than 20\,ms from any recorded peak counts as a different event rather than a mistimed one. We observed that ranking results are insensitive to this choice, with bold and underlined results in \autoref{tab:rollout_results_depth} unchanged at $\lambda=30\,$ms. Higher values of $\lambda$ are more flattering for our \model model, welcoming more variation in timing of generated \acrshort{ELM} peaks. Therefore, $\lambda$ is fixed once at 10\,ms and never tuned per model.

\paragraph{Solution.} The total-variation marginal penalty makes this equivalent to a balanced transportation problem: we augment the cost matrix with one dummy source and one dummy target absorbing unmatched mass at cost $\lambda$ per unit ($M'_{i,m+1}=M'_{n+1,j}=\lambda$, $M'_{n+1,m+1}=0$), with supplies and demands extended by the opposite side's total mass ($a'=(a,\lVert b\rVert_1)$, $b'=(b,\lVert a\rVert_1)$), and solve the resulting balanced problem exactly via network simplex (\texttt{ot.emd}) \citep{flamary_pot_2021}, rather than iteratively. This is the Lagrangian form of partial optimal transport with $\texttt{reg\_m}=2\lambda$ \citep{chizat_scaling_2017}, equivalent to \texttt{ot.partial} \citep{chapel_partial_2020} within $10^{-14}$. The alternative entropic \texttt{lbfgsb\_unbalanced} solver was both slower and inexact at these sizes and is not used.

\paragraph{Interpretation.} $E_{\mathrm{OT}}$ is 1-homogeneous in mass and the scale stems from the base metric, peak prominence in this case. As the signal range is normalized to $[0,1]$, peak prominence is also at most 1 for any single peak. Total mass grows with number of peaks, which will grow with pool span, so magnitudes are comparable only within a table, not against a differently-sized pool. $E_0=\lambda\lVert b\rVert_1$, the cost of predicting no peaks at all, can be a useful scale reference for future work, but is sensitive to ground truth outlier shots without any peak activity. Results are averaged, unweighted, from pool error, to trajectory sample, to shot, and table values are means over shots. $|\Delta N|$ is absolutized per pool before any averaging, so the reported quantity is $\mathbb{E}|\Delta N|$ and errors of opposite sign cannot cancel.

\paragraph{Limitations.} Prominence is a proxy for \gls{elm} energy, but is not a calibrated measure. At the small-scale detection thresholds used, the peak count includes non-\acrshort{ELM} excursions by construction. The metric scores the timing and size of events, not waveform shape, and uses no mode labels, so it is independent of the surrogate mode classifier.

 \newpage
 \section{Additional results}\label{app:additional-results}
 \subsection{Additional rollouts of PlasmaFlow}
\begin{figure}[h]
    \centering
    \includegraphics[width=1\linewidth]{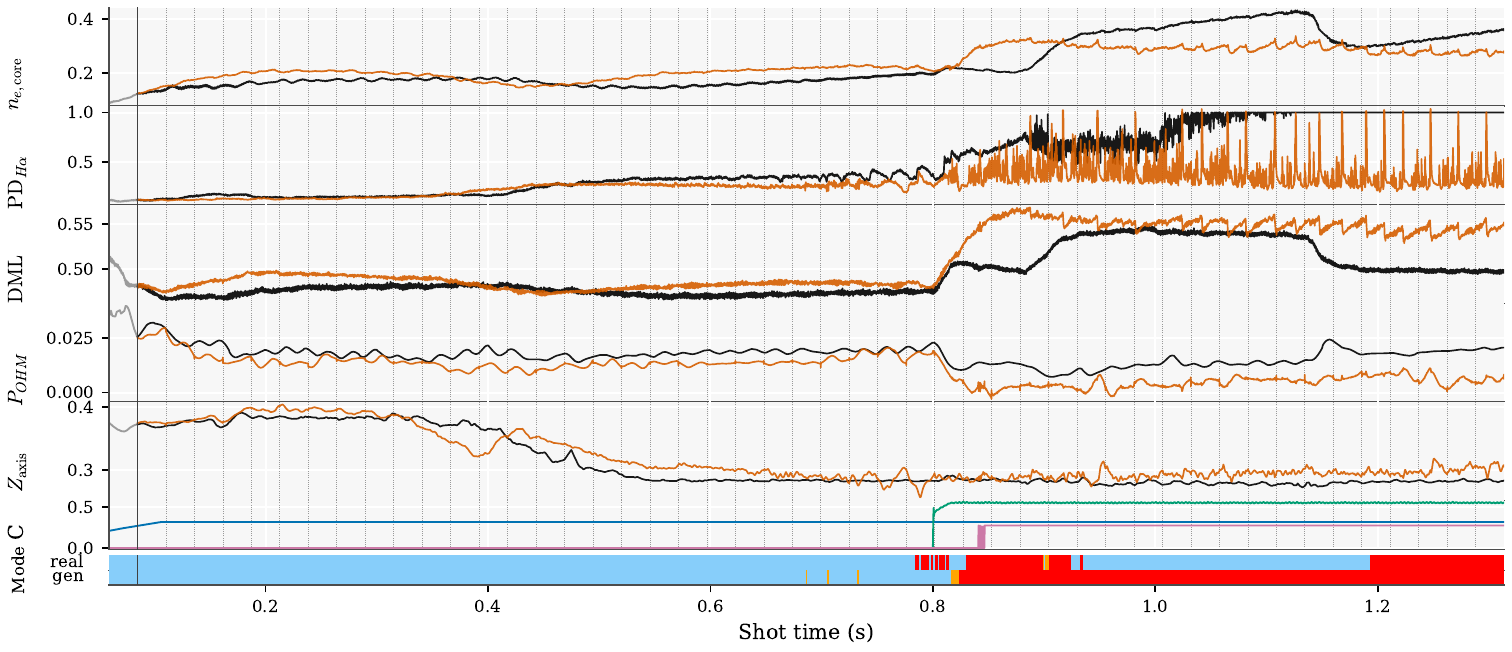}
    \caption{Full rollout of shot 64857, showing a sample from \model with all diagnostics shown. We can see how the model correctly decides to transition to H-mode dynamics, but later still bifurcates into slightly different behavior than the ground truth. The $\diagPD$ gain also seems to be underestimated by the model based on the initial information in $\xwh$.}
    \label{fig:app-plasmaflow-rollout2}
\end{figure}
 \begin{figure}[h]
     \centering
     \includegraphics[width=1\linewidth]{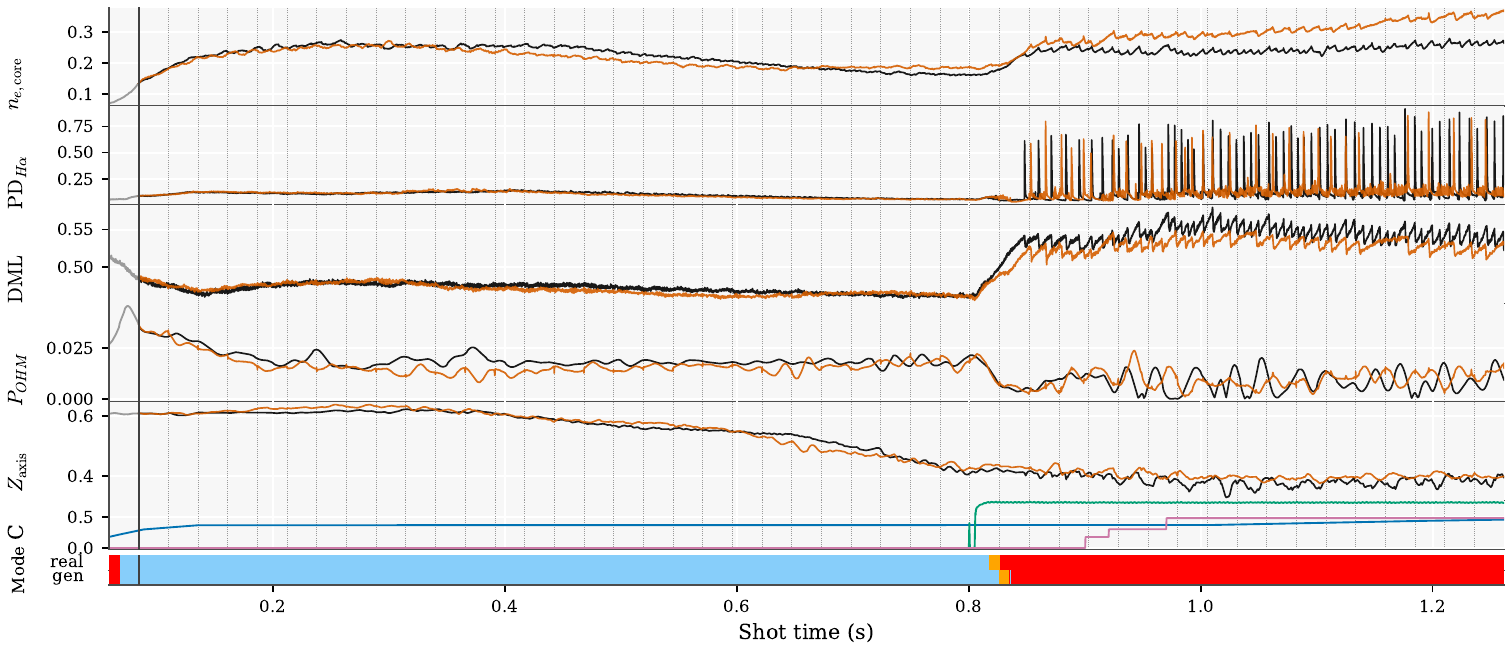}
     \caption{Full rollout of shot 61237. We can see how the model correctly decides to transition to H-mode dynamics, predicting \acrshort{ELM} peaks in the regime where they are expected, with varying timing.}
     \label{fig:app-plasmaflow-rollout3}
 \end{figure}
 \newpage
\subsection{PD channel rollouts compared across models}\label{app:rollout_model_comparisons}

\begin{figure}[h]
    \centering
    \includegraphics[width=1\linewidth]{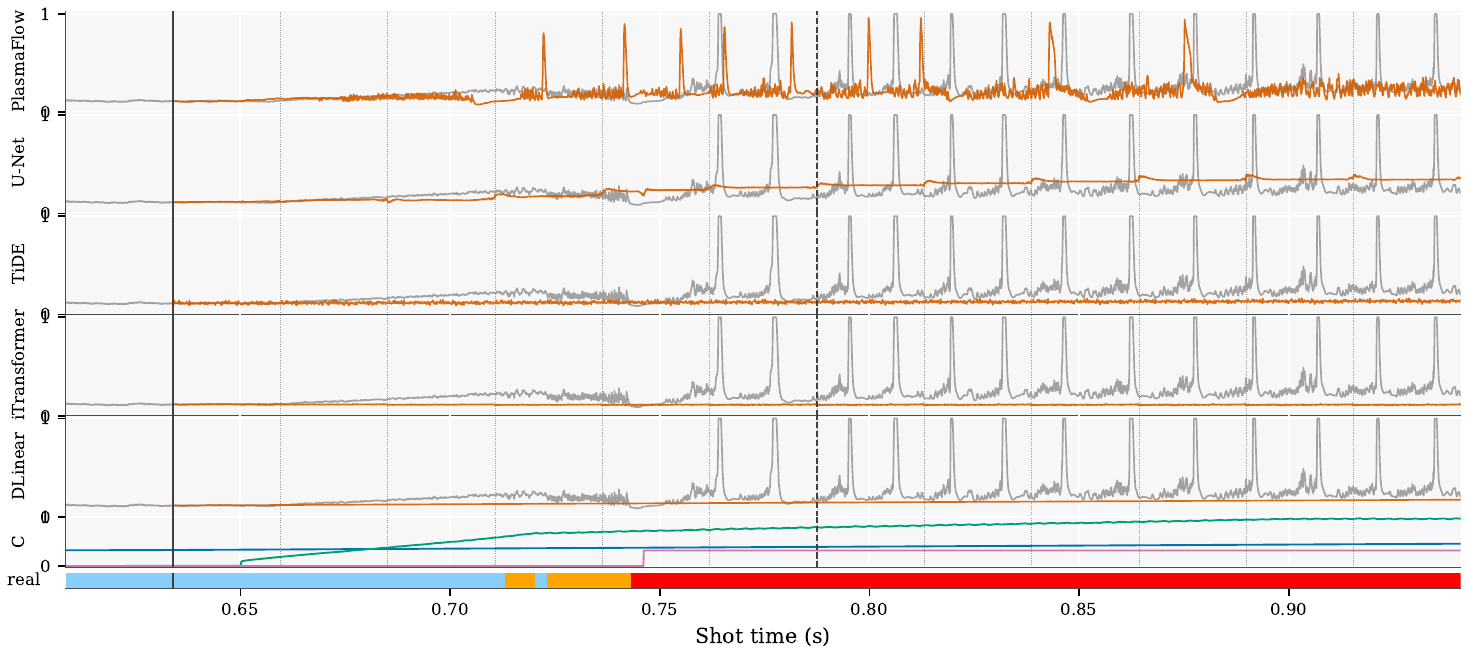}
    \caption{Autoregressive rollout of the \acrshort{PD} signal for shot 73368, one row
    per model. The other channels are generated in tandem, but not shown here. All five models start from the same recorded history window $\xwh$ (grey) at the
    $50\%$ mark of the discharge (solid vertical line), the same point the depth-stratified
    results of \autoref{tab:rollout_results_depth} are computed from, and each then feeds on its
    own output for 12 generated windows. The generated trace (vermilion) is drawn over the recorded
    one (black). Dotted lines mark the chained window boundaries and the dashed line separates the
    early half (windows $0$--$5$) from the late half (windows $6$--$11$) of that table. The control
    covariates $\mathbf{c}$ and the surrogate mode labels of the recorded trace are properties of the shot
    rather than of a model and are therefore shown once, below the rows. The signal is min-max
    normalized to $[0,1]$ over the training split. Only \model produces \acrshort{ELM}-scale bursts at all. The deterministic baselines collapse onto the local mean of the signal and stay there for the remainder of the rollout. \model continues to generate peaks of approximately the correct amplitude and rate through to the end of the rollout, while their individual times diverge from the recorded ones, which is the intended behavior of a sampler under stochastic event timing.}
    \label{fig:app73368_s0}
\end{figure}

\begin{figure}[h]
    \centering
    \includegraphics[width=1\linewidth]{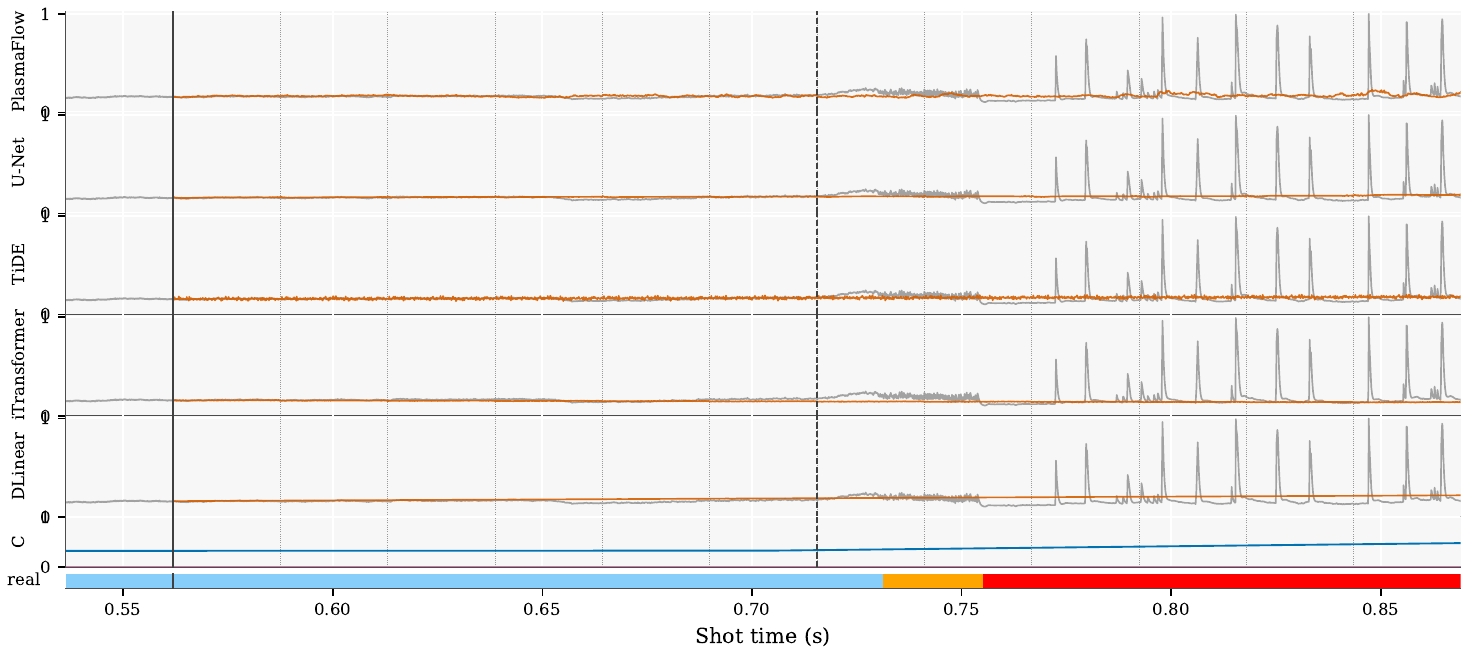}
    \caption{Autoregressive rollout of the \acrshort{PD} signal for shot 79825, one row
per model. The discharge enters H mode inside the rolled-out interval, and this \model sample does not follow the same bursty behavior.}
    \label{fig:app79825_s0}
\end{figure}

\begin{figure}[h]
    \centering
    \includegraphics[width=1\linewidth]{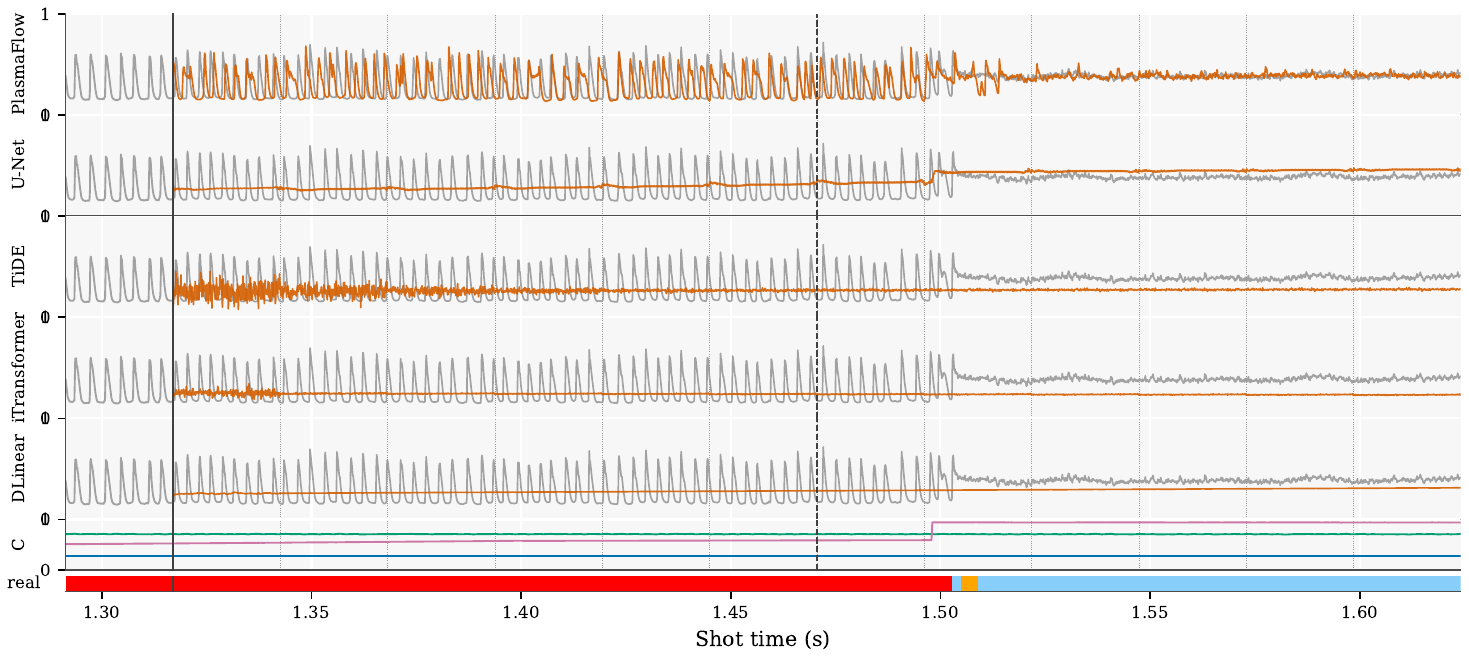}
    \caption{Autoregressive rollout of the \acrshort{PD} signal for shot 77409, one row
per model. This is the longest rollout in the test set. The figure is truncated to the 12 windows the main table scores.}
    \label{fig:app77409_s0}
\end{figure}

\end{document}